\RequirePackage{silence}
\documentclass[runningheads]{llncs}

\usepackage[T1]{fontenc}
\usepackage{booktabs}
\usepackage{tabularx}
\usepackage{tikz}
\usepackage{pifont}
\usepackage{booktabs}
\usepackage{xurl}
\usepackage[hidelinks]{hyperref}
\usepackage{newtxtext}       % 
\usepackage[varvw]{newtxmath}       % selects Times Roman as basic font
\usepackage{booktabs}
\usepackage{array}
\usepackage{graphicx}
\usepackage{xcolor}

\newcommand{\code}[1]{%
  \begingroup
  \setlength{\fboxsep}{1.5pt}%
  \colorbox{black!6}{\small\texttt{#1}}%
  \endgroup
}
\begin{document}
\title{Semantic-Agent: A Framework for Ontology Engineering with LLM-based Agents}
\author{
Puyu Wang\inst{1}\orcidID{0009-0003-8089-4146} \and
Yishun Lu\inst{1}\orcidID{0000-0003-2345-4470} \and
Hang Dong\inst{2}\orcidID{0000-0001-6828-6891} \and
Donna Kurtz\inst{1}\orcidID{0000-0002-2341-5757} \and
David De Roure\inst{1}\orcidID{0000-0001-9074-3016}
}

\authorrunning{P. Wang \textit{et al.}}

\institute{
Oxford e-Research Centre, Department of Engineering Science,
University of Oxford, Oxford, UK\\
\email{puyu.wang@eng.ox.ac.uk, yishun.lu@eng.ox.ac.uk, donna.kurtz@eng.ox.ac.uk,
david.deroure@oerc.ox.ac.uk}
\and
Department of Computer Science,
University of Exeter, Exeter, UK\\
\email{h.dong2@exeter.ac.uk}
}
\maketitle              % typeset the header of the contribution
\begin{abstract}

Language Models have demonstrated capabilities in ontology engineering and related tasks, including ontology exploration, editing, and alignment. In this work, we present Semantic-Agent, an open-source framework that enables language model agents to work with ontologies within a shared persistent workspace across a range of ontology engineering tasks. Semantic Agents provides 64 tools, a command-line interface (CLI), predefined workflows, and six agents that leverage these capabilities. The framework also supports interactive use through a conversational interface or through a Model Context Protocol (MCP) server that integrates with external agentic tools such as Claude Code, enabling interactive, human-in-the-loop ontology engineering. It also supports a non-interactive mode, allowing external applications to invoke its capabilities programmatically and integrate ontology engineering tasks into automated workflows. To validate the framework, we developed an automated end-to-end functional test suite covering 28 ontology engineering tasks, ranging from ontology matching and concept placement to change review and question answering, using a mixture of synthetic and small, widely used ontologies. The evaluation was conducted using a lightweight off-the-shelf model, Claude Haiku~5.5, and Semantic-Agent passes 132 runs out of 139. We also evaluated Semantic Agents on two ontology matching tracks of the Ontology Alignment Evaluation Initiative (OAEI) 2026. For the Anatomy track, it reaches an F1 of 0.955, against 0.951 (the best system of OAEI 2026). For the Digital Humanities track, the best setup reaches a mean F1 of 0.81 with off-the-shelf models, and a mean F1 of 0.80 with an open-weight model, over the eight test cases, against 0.61 for the best system of OAEI 2026. The source code of Semantic-Agent is at \href{https://github.com/Semantic-Agent/Semantic-Agent}{the GitHub Repository}.

\end{abstract}
%
%
%
% GUIDE: ESWC 2027 Resources Track: the resource links go directly after the
% abstract (Resource type, License, DOI, URL). 
% 
\medskip
\noindent
\begin{tabular}{@{}ll@{}}
\textbf{Resource type:} & Software framework / System \\
\textbf{License:} & Apache License 2.0 \\
% \textbf{DOI:} & [To be confirmed upon acceptance] \\
\textbf{URL:} & \url{https://github.com/Semantic-Agent/Semantic-Agent} \\
\end{tabular}

\section{Introduction}
\label{sec:intro}
% About 1.25 pages. Answers Scientific Impact. 
% The contributions, not findings. 

Language Models are already being used for ontology
engineering: to learn and extend ontologies~\cite{payne_llms4ol_2023,merono_penuela_neon-gpt_2025},
to support conversational ontology analysis and testing~\cite{merono_penuela_ontochat_2025},
to place new concepts~\cite{merono_penuela_language_2024},
and to align ontologies~\cite{he_bertmap_2022,hertling_olala_2023,qiang_agent-om_2024}. More recently, rapid advances in Large Language Models (LLMs) and LLM-based agents have enabled agentic systems not only to call tools and software and interact with computer environments \cite{yang_swe-agent_2024}, but also to autonomously execute complex, multi-step, long-horizon computational workflows \cite{kwa_measuring_2026}. These advances open up new opportunities to automate a wide range of ontology engineering and knowledge engineering tasks using LLM-based agents.

The general-purpose coding agents, for example, Claude 
Code\footnote{https://claude.com/product/claude-code}, have already demonstrated the potential and are being used by practitioners and curators~\cite{tan_cell_2026,carbon_agents_2026}. However, most existing approaches either focus on a limited set of tasks within predefined pipelines \cite{li_large_2026} or provide general-purpose agents with access to ontology files, relying on prompting and ad hoc code generation to carry out ontology engineering tasks \cite{val-calvo_ontogenix_2025}. On the other hand, using the OntoAxiom benchmark~\cite{bakker_ontology_2025},
Rovai~\cite{rovai_open_2026} found that an LLM with
structured tool access achieved substantially higher
F1 scores in axiom identification than when reading
ontology files directly.

To leverage the capabilities of LLM-based agents for ontology engineering and maintenance over time, three challenges need to be addressed. The first is \textit{memory}: how to maintain a \emph{shared, persistent memory} in which
the information agents acquire, the changes they propose, the
alignments they produce, and the decisions made by users are
preserved and remain accessible across tasks and sessions.

The second is \emph{control}: how to ensure that users retain
ultimate authority while granting agents sufficient autonomy to
carry out long-horizon tasks. Permissions, including the authority
to accept changes, must be defined by users rather than determined
by agent prompts, and enforced consistently across both interactive
and automated workflows.

The third is \emph{balancing flexibility, generality, and predictability}:
how to accommodate diverse ontology engineering tasks while
ensuring predictable and reliable agent behaviour, without
requiring users to develop or modify tools for each new task.
Although general-purpose agents such as Claude Code can perform
a very wide range of tasks, it is difficult to establish certainty 
in advance which tasks they can reliably accomplish and how
they will carry them out.

This paper presents \textbf{Semantic-Agent}, an open-source framework in which
language-model agents and users work on OWL and RDFS ontologies through
one set of tools, within a workspace in which each change can be recorded, tracked, and reviewed. Its
contributions, as an agentic system, are:

\begin{enumerate}
  \item \textbf{A framework and persistent workspace for agent-based ontology
  engineering.} Each of its 64 tools has a single implementation. The command line, interactive chat, non-interactive mode and MCP server share a tool registry.
  \item \textbf{A review mechanism for ontology change.} Versioned
  records, designed as \emph{blocks}, hold the statements an agent has read. \emph{Proposals}
  specify the exact statements to add and remove, reference the block versions
  on which they are based, and are refused if these have changed. Accepted
  changes are stored in a replayable overlay, and verified content is kept as
  named graphs in a SPARQL endpoint that later agents can query.
  \item \textbf{Agents and pipelines for ontology engineering tasks}: question
  answering, editing, ontology matching (including large ontologies), concept
  placement and subsumption completion, with commercial or self-hosted
  open-weight models, inside one system. Semantic-Agent supports these tasks with memory, execution history, and tooling shared.
  \item \textbf{Evaluation resources}: an end-to-end functional test suite of 28
  tasks with known answers. 
  
\end{enumerate}
In our benchmark against the Digital Humanities track dataset of OAEI 2026, the matching agent
achieves a mean F1 score of 0.81 with an off-the-shelf model, Claude
Fable~5.2\footnote{Anthropic, \texttt{claude-fable-5-2}}, and 0.80
with a 26.4-billion-parameter open-weight, mixture-of-experts reasoning model,
Inkling-2-Mini\footnote{\url{https://huggingface.co/thinkingmachines/Inkling-2-Mini}},
compared with 0.61 for the best participating system. On the Anatomy track dataset, our best reaches an F1 of 0.955, against 0.951. 

\section{Related Work}
\paragraph{Tools for agents on OWL ontologies.}
Few existing tools have a scope comparable to that of
Semantic-Agent. Among them, Open Ontologies~\cite{rovai_open_2026}
is particularly closely related. It exposes ontology engineering
tools through the Model Context Protocol (MCP), including
ontology construction, alignment, OWL reasoning, and a
plan--apply--rollback workflow for managing changes. Other MCP servers address more specialised tasks.
OWL-MCP~\cite{noauthor_owl_nodate} allows agents to retrieve,
add, and remove OWL axioms, while the MCP server of
OLS4~\cite{mclaughlin_ols4_2025} % 
\footnote{\url{https://www.ebi.ac.uk/ols4/mcp}}
provides access to ontology
terms and their hierarchical relationships.
The Ontology Access Kit
(OAK)~\cite{chris_mungall_incatoolsontology-access-kit_2026}
provides a broader collection of programmatic interfaces for
ontology access, editing, and mapping, together with an
LLM adapter.

\paragraph{Matching agents.}
Several systems employ LLM agents specifically for ontology
matching. Agent-OM~\cite{qiang_agent-om_2024} employs two
agents for information retrieval and matching, supported by
a shared memory.
DRAMA~\cite{oefler_drama_2026} adopts a multi-agent
architecture in which a matching agent proposes correspondences
and a critic agent challenges them through iterative debate.
It achieved the highest F1 score among the systems participating
in the Anatomy track of OAEI~2026.
KROMA~\cite{garijo_kroma_2026} combines retrieval-augmented
generation with structural and lexical information to identify
equivalent concepts across ontologies.

\begin{table}[tbp]
\caption{Criteria used to compare agentic systems for
ontology engineering.}
\label{tab:criteria}
\centering
\footnotesize
\setlength{\tabcolsep}{5pt}
\begin{tabularx}{\textwidth}{@{}llX@{}}
\toprule
Category & ID & Criterion \\
\midrule

Architecture
 & A & A model/agent iteratively selects and
 invokes tools to complete the task
 ($\sim$ denotes a predefined LLM pipeline). \\
 & M & MCP server providing access to external clients. \\

\midrule

Tasks
 & E & Equivalence matching between two ontologies. \\
 & R & LLM-based identification of non-equivalence
 relations between ontologies, including subsumption
 and broader or narrower mappings. \\
 & P & Subsumption prediction and concept placement within
 an ontology ($\sim$ denotes support for only one). \\
 & T & Authoring of new ontology terms or axioms. \\
 & Q & Elicitation or evaluation of competency questions ($\sim$ denotes partial support). \\
 & O & Formal OWL reasoning. \\

\midrule

Governance
 & H & Human approval of individual proposed changes ($\sim$ denotes selective review, certification or batch approval). \\
 & V & Proposals linked to versioned evidence and
 checked for staleness before acceptance. \\
 & D & Verified decisions retained and made available
 to agents across subsequent runs ($\sim$ denotes results stored but subsequent access is unclear). \\

\bottomrule
\end{tabularx}
\end{table}

\begin{table}[tbp]
\caption{Comparison of Semantic-Agent with selected agentic
systems for ontology engineering, based on published papers
and, where available, public source code and documentation.
The criteria are defined in Table~\ref{tab:criteria}.}
\label{tab:related}
\centering
\scriptsize
\setlength{\tabcolsep}{3.5pt}

\begin{tabular}{@{}lccccccccccc@{}}
\toprule
 & \multicolumn{2}{c}{Architecture}
 & \multicolumn{6}{c}{Tasks}
 & \multicolumn{3}{c}{Governance} \\
\cmidrule(lr){2-3}
\cmidrule(lr){4-9}
\cmidrule(lr){10-12}

System or Workflow & A & M & E & R & P & T & Q & O & H & V & D \\
\midrule

\multicolumn{12}{@{}l}{\emph{Matching agents}} \\

Agent-OM~\cite{qiang_agent-om_2024}
 & $\sim$  & -- & $\surd$ & $\times$
 & -- & -- & -- & $\times$
 &  -- & -- & -- \\

DRAMA~\cite{oefler_drama_2026}
 & $\surd$ & -- & $\surd$ & $\times$
 & -- & -- & -- &$\times$
 & -- & -- & $\sim$ \\

KROMA~\cite{garijo_kroma_2026}
 & $\sim$ & -- & $\surd$ & $\times$
 & -- & -- & -- & $\times$
 & $\sim$ & -- & -- \\

\midrule
\multicolumn{12}{@{}l}{\emph{Ontology requirements and construction}} \\

Auto Ontology~\cite{noauthor_nvidiaauto-ontology_2026}
 & $\sim$\textsuperscript{a} & $\surd$
 & -- & -- & -- & $\surd$ & -- & --
 & $\sim$\textsuperscript{b} &$\sim$ & $\sim$ \\
 
OntoChat~\cite{merono_penuela_ontochat_2025}
 & $\sim$ & --  & -- & -- & -- & --
 & $\surd$ & --  &$\sim$ & -- & -- \\
 
\midrule
\multicolumn{12}{@{}l}{
\emph{Tools for agents on OWL ontologies}} \\

Open Ontologies~\cite{rovai_open_2026}
 & $\surd$\textsuperscript{c} & $\surd$
 & $\surd$ & $\sim$ & ? & $\surd$ & $\sim$ & $\surd$
 & $\sim$ & $\times$ & $\surd$\textsuperscript{d} \\

OAK with its LLM adapter%
~\cite{chris_mungall_incatoolsontology-access-kit_2026}
 & $\sim$ & -- & $\surd$ & $\times$
 & $\times$ & $\surd$ & -- & $\sim$\textsuperscript{e}
 & $\times$ & $\times$ & $\times$ \\

OntoGPT~\cite{caufield_structured_2024} & $\sim$ & -- & $\sim$ & $\surd$ & $\sim$ & $\surd$ & -- & -- & -- & -- & -- \\

\midrule
\multicolumn{12}{@{}l}{
\emph{Agentic curation workflows}} \\

Cell Ontology pull-request agents~\cite{tan_cell_2026}
 & $\surd$\textsuperscript{f} & $\times$
 & -- & -- & ? & $\surd$ & -- & $\surd$
 & $\sim$ & $\sim$ & $\sim$ \\

DisMech~\cite{monarch_initiative_dismech_2026}
 & $\surd$\textsuperscript{f} & -- 
 & $\sim$ & $\surd$ & $\sim$ & $\surd$ & -- & --
 & $\sim$ & -- & $\surd$ \\

\midrule

\textbf{Semantic-Agent}
 & $\surd$ & $\surd$ & $\surd$ & $\surd$
 & $\surd$ & $\surd$ & $\sim$ & $\times$
 & $\surd$\textsuperscript{g} & $\surd$ & $\surd$ \\

\bottomrule
\end{tabular}

\smallskip

\begin{minipage}{\linewidth}
\scriptsize
\raggedright

$\surd$ supported,
$\sim$ partially supported,
$\times$ unsupported,
-- not applicable,
? insufficient evidence.

\smallskip

\textsuperscript{a}~Ontology generation follows a predefined
pipeline, while question answering uses an iterative agent loop.

\textsuperscript{b}~Experts can certify individual elements.
Certification is not documented as a prerequisite for their use.

\textsuperscript{c}~The agent loop is provided through an
external MCP client or Open Ontologies Studio.

\textsuperscript{d}~Supports alignment feedback and
persistent competency question verdicts, but does not
check whether evidence has changed before applying changes.

\textsuperscript{e}~OWL reasoning is available through an experimental ROBOT integration. (\url{https://github.com/INCATools/oakx-robot}).

\textsuperscript{f}~The agent loop is provided by a
third-party agent framework.

\textsuperscript{g}~Human approval is required by default.
In automatic mode, the agent makes the decision and records its justification.

\end{minipage}
\end{table}

\paragraph{Ontology construction and curation.}
NVIDIA Auto Ontology~\cite{noauthor_nvidiaauto-ontology_2026}
constructs semantic models from enterprise data and metadata,
supports expert certification, and makes the resulting models
available to agents through MCP.
Agentic workflows have also been adopted in ontology and
knowledge base curation. Examples include agents that propose
changes to the Cell Ontology through GitHub pull requests~\cite{tan_cell_2026} and the agent-assisted curation
of DisMech~\cite{monarch_initiative_dismech_2026}.
These workflows integrate automated contributions with
existing mechanisms for human review and version control.

\paragraph{Positioning.}
Table~\ref{tab:related} compares Semantic-Agent with these
systems using the criteria defined in Table~\ref{tab:criteria}.
The distinguishing feature of Semantic-Agent is the integration
of multiple ontology engineering tasks within a shared,
persistent workspace. Memory, execution history, and tools
are shared across tasks, allowing agents to reuse previously
 verified decisions. 
% Changes are represented as explicit
% proposals linked to versioned evidence and are subject to
% user-defined approval policies. This allows users to control
% the degree of automation while retaining a record of the
% decisions made by both users and agents.

\section{Semantic-Agent}
Semantic-Agent is designed to support human–agent collaboration in ontology engineering, enabling agents to carry out tasks while allowing users to review, assess, and audit their results, either immediately or at a later stage, without requiring detailed technical knowledge of how the tasks are performed. From this design objective, we derive eight requirements.

\begin{description}
\item[R1 Unmodified originals.] Original ontology files are not modified.
Changes are stored separately and applied as an overlay to the original
ontology. Updated ontologies can be exported in RDF or OWL format and
subsequently re-imported as new versions. This workflow must be explicitly
initiated by a user, although its execution may be delegated to an agent.

\item[R2 Exact changes.] Each proposed change is represented as a proposal
that explicitly lists the statements to be added and removed. Upon approval,
the applied change is exactly the same as the reviewed proposal.

\item[R3 Versioned evidence.] A proposal can reference the versions of the
information on which it is based and is rejected if any of the referenced
information has changed.

\item[R4 Human control.] The system must enforce user-defined permissions
over operations, including proposing, accepting, and rejecting changes,
across interactive and non-interactive modes. 

\item[R5 Replayable records.] Each decision is recorded alongside
its author and the fingerprints of the proposal, its supporting evidence,
and the ontology before and after the change. Accepted changes can be
replayed to reconstruct the ontology state and verify it against the
stored files.

\item[R6 Single implementation.] Agent-callable tools, CLI commands,
and commands issued in interactive chat share the same underlying
implementation, providing users, internal agents, external agentic
systems, and other applications with a unified and consistent way
to interact with the system.
  \item[R7 Interoperability.] Ontologies, memory and alignments use OWL, RDF,
  SPARQL, SKOS, SSSOM and the Alignment format. 
\item[R8 Data protection and safety.] API keys remain in the user's shell,
absolute file paths are not disclosed to the model, and the model provider
is identified before any data is transmitted. Agents are restricted to
modifying files within the project workspace unless explicitly authorised
by the user to operate outside it (case by case approval). Access to sensitive information or system location, 
including credentials, SSH keys, and their standard storage locations,
is prohibited.

\end{description}
\begin{figure}[t]
\centering
\includegraphics[width=\textwidth]{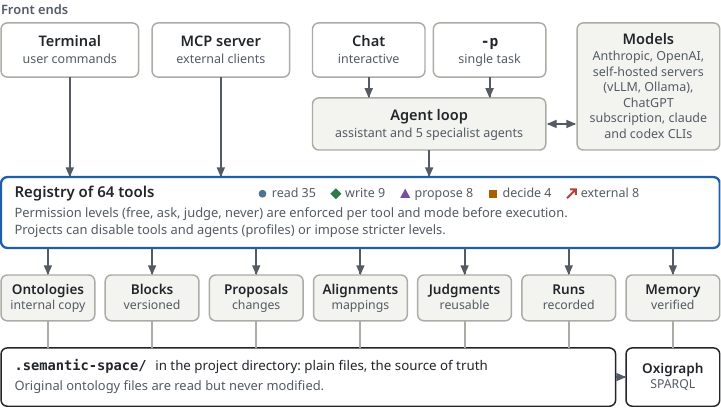}
\Description{Box diagram. Four front ends (terminal, chat, non-interactive mode,
MCP server) call one tool registry, which enforces permission levels and leads to
the components of a project: ontologies, blocks, proposals, alignments and
judgments, memory and run records, stored in the project's workspace and a managed
SPARQL endpoint. Model providers sit beside the agent loop.}
\caption{Architecture of Semantic-Agent. Users, the framework's agents and
external MCP clients access the same tools through a single registry, which
enforces the permission control of each tool for different agents. }
\label{fig:architecture}
\end{figure}
\subsection{Architecture}
\label{sec:architecture}
Semantic-Agent is a Python package with a command-line program,
\texttt{semantic-agent}. A \code{project}  is a user directory in which the
framework maintains a hidden subdirectory \code{.semantic-space/}, as its workspace. The workspace
contains an internal copy of each ontology, accepted changes, blocks,
proposals, alignments and judgments, the decision log, the records of agent
runs, and a managed Oxigraph store~\cite{pellissier_tanon_oxigraph_nodate}. All records are plain files,
from which the triple store can be rebuilt. A lock file ensures that only one program
modifies a project at a time, and the state of each ontology is compared with
its records at startup. Figure~\ref{fig:architecture} shows the main components.

Semantic-Agent reads ontologies in eight formats using the packages
\code{rdflib}~\cite{krech_rdflib_2023} and
\code{py-horned-owl}~\cite{lord_horned-owl_2024}, and detects changes to them
through content-based fingerprinting. Its tools are Python functions, most of which are designed to perform a minimal operation on an ontology or a file,
such as reading a class from an ontology or editing a line in a text file. Some tools carry out more complex operations, such as finding a missing subclass axiom. Tools are accessible
via the CLI, an interactive chat, a non-interactive mode (\code{-p}), and MCP, with  different permission setup for tools. In the chat, the agent calls tools autonomously or, where the permission settings
require it, asks for user approval. Users can also run
commands directly in the CLI including asking an agent to execute a specific task. Non-interactive mode is invoked using \code{semantic-agent -p}, which executes a task in a single run without requiring user interaction. This mode is designed to support programmatic use of Semantic-Agent.

\subsection{Blocks: Recorded, Versioned Evidence}
\label{sec:blocks}

\begin{figure}[t]
\centering
\includegraphics[width=\textwidth]{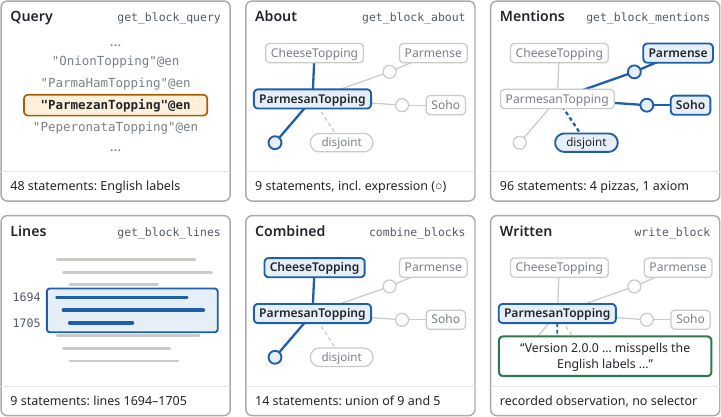}
\Description{Six panels, each showing one way of obtaining a block and the tool
that does it. Query (get\_block\_query): a list of English labels in which the
misspelled label ParmezanTopping is highlighted; 48 statements. About
(get\_block\_about): the class ParmesanTopping with its superclass CheeseTopping
and a class expression drawn as a circle; 9 statements. Mentions
(get\_block\_mentions): the pizzas Parmense and Soho, which refer to
ParmesanTopping through class expressions, and a disjointness axiom; 96
statements. Lines (get\_block\_lines): lines 1694 to 1705 of the file; 9
statements. Combined (combine\_blocks): the blocks about ParmesanTopping and
CheeseTopping together; 14 statements. Written (write\_block): a note on
ParmesanTopping stating that version 2.0.0 misspells its English labels; no
selector.}

\caption{Ways of obtaining a block, with the tool for each, illustrated with the
class \code{ParmesanTopping} of the Pizza ontology (version 2.0.0). Selected
content is highlighted, and each panel gives the number of statements retrieved.
Of the four pizza classes that mention \code{ParmesanTopping},  Parmense and
Soho are shown in the \code{Mentions} block. The query over the English labels finds the misspelled label.
Circles denote class expressions, such as
$\exists \mathit{hasTopping}.\mathit{ParmesanTopping}$ in the \emph{Mentions}
block. A written block records an
observation by a user or agent; as it is not retrieved from the ontology, it has
no selector.}

\label{fig:block-ways}
\end{figure}

\begin{figure}[t]
\centering
\includegraphics[width=\textwidth]{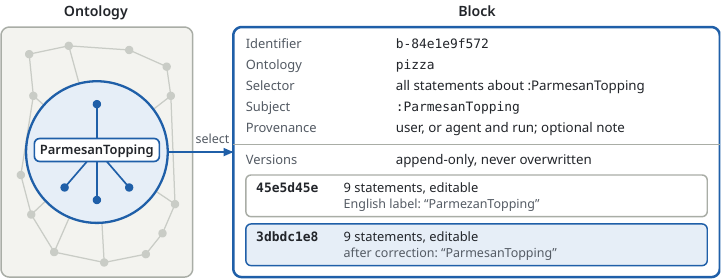}
\Description{Left: an ontology drawn as a graph, with the statements about
ParmesanTopping selected. Right: the block, with its identifier, ontology,
selector, subject and provenance, and two versions of 9 statements each: the first
with the misspelled label ParmezanTopping, the second with the corrected label.}
\caption{Structure of a block, illustrated with the class \code{ParmesanTopping}.
The selector specifies how its statements are retrieved. Retrieving the block
after the label has been corrected adds a new version and preserves the previous
one, so that the evidence presented to a user or model remains available.}
\label{fig:block-anatomy}
\end{figure}
\begin{figure}[t]
\centering
\includegraphics[width=\textwidth]{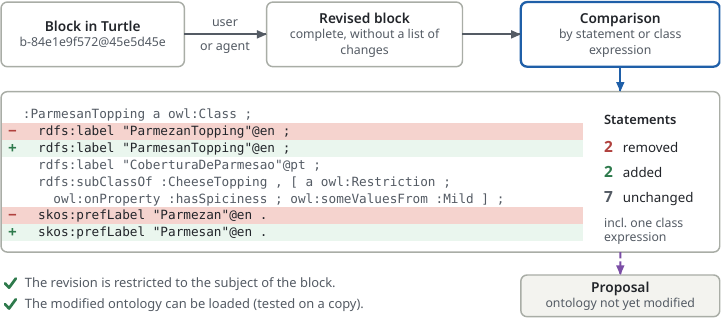}
\Description{A block about ParmesanTopping in Turtle, its revised version with
corrected labels, and the statements to remove and to add that the framework
derives from the two.}
\caption{Editing a block. A revised version of the complete block is submitted,
and the framework derives the statements to be removed and added. Agents use the
same mechanism through the tool \code{propose\_replace}.}
\label{fig:block-edit}
\end{figure}

Ontologies are often too large to be passed to a language model in full, and too fragile
to be edited by a model as text. We introduce \code{Blocks}, a set of statements from one
ontology together with the \code{selector} field to retrieve them again, to address this. Selectors cover five ways to cover statements (Figure~\ref{fig:block-ways}): all
statements about an entity, such as a class (\emph{About}); statements elsewhere
in the ontology that refer to this entity (\emph{Mentions}); a range of lines in
the file (\emph{Lines}); the result of a SPARQL \code{CONSTRUCT} query
(\emph{Query}); and the union of several blocks (\emph{Combined}). A block can also be
\emph{written}; it then records an observation by a user or agent. Class
expressions built on blank nodes, such as existential restrictions, are always
included in full.  Figure~\ref{fig:block-anatomy} shows a block about the class
\code{ParmesanTopping} of the Pizza ontology, whose English labels are misspelled
in version 2.0.0, and Figure~\ref{fig:block-edit} shows how it is edited.

When a block is retrieved again, any difference from its latest version results
in a new version. A block is editable only if all of its statements are
contained in the ontology and no class expression is truncated. Its version is
checked when a proposal is created from it and again when the proposal is
accepted. If the ontology has changed in the meantime, the proposal is refused
and must be recreated from the current version. This is analogous to optimistic
concurrency control in database systems.

\subsection{Proposals and Decisions}
\label{sec:proposals}
Agents can create proposals to edit an ontology. 
There are three kinds of proposal: \code{add} introduces new statements,
\code{remove} deletes the statements of a block, and \code{replace} substitutes
a revised version for a block. Models edit ontologies through \code{replace}:
given a block in Turtle, the model returns the revised Turtle (as shown in Figure~\ref{fig:block-edit}), and the framework
derives the changes at the level of individual statements and class
expressions. Before a proposal is stored, the framework verifies that the Turtle
can be parsed, that a revision is restricted to the subject of its block, and
that the modified ontology can be loaded. Moreover, an entity can only be removed together with all statements that refer to it.

\begin{figure}[t]
\centering
\includegraphics[width=\textwidth]{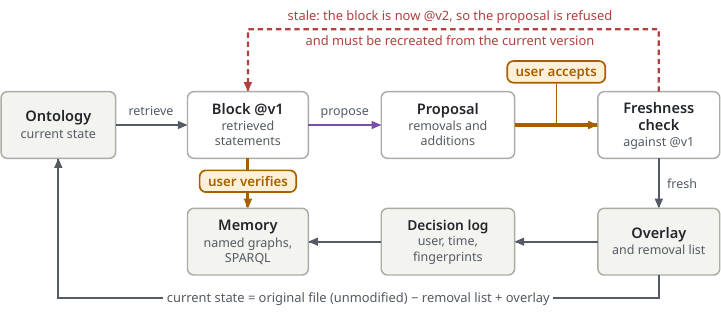}
\Description{A horizontal flow: a block is retrieved, a replacement is proposed,
the user reviews and accepts it, the change goes to the overlay and the removal
list and the decision log, and the block is verified into memory. A dashed path
shows a proposal refused as stale because the block changed.}
\caption{Life cycle of a change. A proposal records the block version on which it
is based. When the user accepts it, the block is retrieved again; if its content
has changed, the proposal is refused as stale (dashed path). Verified blocks are
kept in long-term memory.}
\label{fig:lifecycle}
\end{figure}

A proposal is decided with \code{proposal accept} or \code{proposal reject}.
On acceptance, the framework repeats the freshness check, writes added
statements to an \code{overlay} and removed statements to a \code{removal list},
reloads the ontology, and restores both files if the result deviates from the
intended change. The decision log records the time, the proposal, the decision,
its author, and the ontology's fingerprints before and after. The command
\code{check} replays all accepted changes and compares the result with the
stored files. Figure~\ref{fig:lifecycle} shows the life cycle of a change.

\subsection{Agents and Pipelines}
\label{sec:agents}

Agents share one execution loop. The model receives its instructions, a
briefing on the project, the task, and the required tools. It calls tools until
it submits a result with \code{finish} or terminates with
\code{give\_up}. The framework validates the schema and the references of the
result before accepting it. Runs can be limited in steps and time, and every step is
recorded and can be inspected with \code{run show}. Table~\ref{tab:agents}
lists the six agents: the assistant, which interacts with the user, and five
specialists (or subagents), which the user or the assistant can start with a self-contained
goal.

\begin{table}[t]
\caption{Agents of Semantic-Agent~0.1.0b1. Tool counts exclude \code{finish},
\code{give\_up} and \code{hand\_over}.}
\label{tab:agents}
\centering
\small
\begin{tabular}{@{}lrp{7.6cm}@{}}
\hline
Agent & Tools & Task and required result \\
\hline
assistant     & 62 & interacts with the user in a chat; requests confirmation
                     where required \\
explorer      & 9  & answers questions about the ontologies;
 \\
editor        & 14 & translates a requested change into proposals for review \\
matcher       & 12 & matches two ontologies; returns one alignment with a
                     relation and a justification for each mapping \\
large-matcher & 18 & matches two large ontologies part by part;  \\
placer        & 11 & determines the position of a new concept; returns one
                     proposal that adds one class below the stated
                     superclasses \\
\hline
\end{tabular}
\end{table}

\paragraph{Matching.} The \code{matcher} explores both hierarchies from the
top, retrieves candidates with similar spelling or shared words, and reads the
entities to be compared at one of three levels of detail. These descriptions
contain only information stated in the ontologies. Candidates serve only as
suggestions, since equivalent entities may have entirely different names. For uncertain pairs, the \code{matcher} can request a limited number of second
opinions from the same model or, if configured, from a different model; these are advisory, and the resulting mapping references the judgment on which it is based. Large ontologies can be matched by one subtree at
a time, or the task can be automatically handed over to the \code{large-matcher} by \code{matcher}, which
partitions the smaller ontology (among the two ontologies being matched), submits up to ten entities per model request,
and maintains notes as a record when matching. Each mapping is stored
with its relation (equivalent, broader or narrower), a justification, and a
marker that it was found by an agent. Alignments can be exported in
SSSOM~\cite{matentzoglu_simple_2022}.

\paragraph{Fixed pipelines.} Recurring tasks are also available as fixed
pipelines, which call a model at defined steps rather than letting it choose its
tools. \code{alignment match} aligns two ontologies by lexical matching alone
(\code{--method words}) or by model judgments of candidate pairs
(\code{--method judgments}); judgments are stored, so that when an ontology changes, only the affected
entities need to be reassessed. \code{subsumption candidates} identifies, by lexical overlap,
pairs of classes within one ontology for which a subclass axiom may be missing,
and \code{subsumption propose} asks a model to judge each pair and creates a
proposal for each subclass axiom of which the model is certain.
%\subsection{Context Window}

\section{Evaluation}
\subsection{Functional Evaluation}
\label{sec:functional}

We evaluated Semantic-Agent (version 0.1.0b1) on 28 end-to-end tasks
covering core functions, practical use cases, and downstream
applications. Each task has a
known answer, obtained by removing axioms, introducing errors,
or generating ontologies with predefined properties.

We primarily used synthetic ontologies with feature-based
subsumption relations and invented labels to minimise reliance
on prior model knowledge. We also used Pizza and CIDOC-CRM.
Each test item
was executed once in a fresh project, scored automatically,
and compared with a non-LLM baseline where available.
Model-based runs used Claude Haiku~5.5 at medium reasoning effort.

\paragraph{Results.}

Semantic-Agent passed 132 of 139 runs (95.0\%): 94 of 99 runs with the
model and 38 of 40 runs of deterministic commands. One response was manually marked as correct because it was semantically correct despite failing the automated scoring criterion due to its format. The seven failures involved duplicate concept creation, subsumption prediction on Pizza, incomplete format in SSSOM export, and missed correspondences between classes with uninformative labels. 
Four are errors of the model's judgement: the two
duplicate concepts and the two subsumption predictions on Pizza. One is related to missing correspondences, mainly due to the model, which stopped after
the pairs with equal names; it also exposes a gap in the system, which
proposes candidates from names and labels but not from definitions. A
stronger model may resolve these five, although we did not test this. The
remaining two, in SSSOM export, are due to a known limitation of the system, and will be fixed in a future release.

%Since each test item was executed only once, these results
%demonstrate functional coverage rather than reliability across
%repeated runs or the quality of the result.

\subsection{Ontology Matching on the OAEI 2026 Tracks}
\label{sec:matching}

We evaluated the two matching agents on two tracks of OAEI~2026 that differ in
size and kind: the \code{matcher} on the Digital Humanities (DH) track, which
aligns small SKOS vocabularies, and the \code{large-matcher} on the Anatomy
track, which aligns two OWL ontologies of about 3,000 classes each. All
alignments were scored with our own scripts, which we validated against the
evaluation of the OAEI on their published results. Our scripts reproduce their precision, recall and F1. 

\paragraph{Humanities track.} The track comprises eight test cases with
vocabularies from archaeology, cultural heritage and humanities, and
evaluates equivalences only~\cite{kraus_gold_2024}. We ran the \code{matcher} three times per test case under two settings: with and without the \code{second-opinion} tool. Although
this tool is designed to allow an agent to consult a more capable
model when uncertain, in our experiments, second opinions were
provided by the same model as the matching agent. 
The task asked for
equivalent pairs only, with the source vocabulary first.  Four off-the-shelf models, Claude Fable~5.2\footnote{\url{https://platform.claude.com/docs/en/models/fable-5-2/overview}}, Claude Haiku~5.5\footnote{\url{https://platform.claude.com/docs/en/models/haiku-5-5/overview}}, Claude Opus~5.5\footnote{\url{https://platform.claude.com/docs/en/models/opus-5-5/overview}},  and GPT-6 Luna\footnote{OpenAI, \texttt{gpt-6-luna}, through
the OpenAI API.}, were used at medium reasoning effort. Six open-weight models,
Inkling-2-mini\footnote{\url{https://huggingface.co/thinkingmachines/Inkling-2-Mini}
}, Qwen4-35b-a3b\footnote{\url{https://huggingface.co/Qwen/Qwen4-35B-A3B-FP8}
},
Bienenelfe-1.1\footnote{\url{https://huggingface.co/Aleph-Alpha/Bienenelfe-1.1}
}, Qwen3.5-27b\footnote{\url{https://huggingface.co/Qwen/Qwen3.5-27B}},
Gigachat4-37b-a4b\footnote{\url{https://huggingface.co/ai-sage/GigaChat4-37B-A4B}
} and Spark-x2.6-4b\footnote{\url{https://huggingface.co/XHToken/Spark-X2.6-4B}
}, were served with vLLM~\cite{kwon_efficient_2023} on a GPU cluster;
480 runs in all. Because inkling-2-mini can easily reach the step limit, its runs received a reminder to finish the task after 60 and 100 steps; its task, tools and configuration were otherwise the same as other models. All runs for DH dataset used an
earlier version of the framework (commit \code{d28cb62}, tagged on Git). The export retains equivalences,
oriented from source to target; across all runs it removed one mapping and
reoriented none. As in the track, the alignments were scored against the
reference alignments of dataset v1.1.0, and we report the mean over the eight test cases~\cite{felixfrizzy_felixfrizzydh-benchmark_2026}. The matcher was instructed to identify equivalent pairs only, with no explicit instructions or configuration regarding mapping cardinality.

\begin{table}[t]
\caption{Results against the OAEI 2026 Humanities track: mean precision (P),
recall (R) and F1 over the eight test cases. The \code{matcher} agent was called directly via the cli with each model, three runs per test case; P, R and F1 without
second opinions, F1$_{\mathrm{SO}}$ with second opinions option on. OAEI 2026 participants as
published~\cite{felixfrizzy_felixfrizzydh-benchmark_2026}. The best value of each column is in bold.}
\label{tab:dh}
\centering
\small
\setlength{\tabcolsep}{7pt}
\begin{tabular}{@{}lcccc@{}}
\hline
System & P & R & F1 & F1$_{\mathrm{SO}}$ \\
\hline
\multicolumn{5}{@{}l}{\emph{Semantic-Agent, off-the-shelf LLMs}} \\
\hspace{1em}Claude Fable 5.2   & 0.81 & \textbf{0.81} & \textbf{0.81} & \textbf{0.80} \\
\hspace{1em}Claude Opus 5.5    & 0.85 & 0.78 & 0.80 & \textbf{0.80} \\
\hspace{1em}Claude Haiku 5.5   & 0.86 & 0.66 & 0.73 & 0.70 \\
\hspace{1em}GPT-6 Luna         & \textbf{0.90} & 0.47 & 0.59 & 0.59 \\
\multicolumn{5}{@{}l}{\emph{Semantic-Agent, open LLMs}} \\
\hspace{1em}Inkling-2-mini$^\ast$ & 0.85 & 0.76 & 0.79 & \textbf{0.80} \\
\hspace{1em}Qwen4-35b-a3b      & 0.84 & 0.62 & 0.70 & 0.67 \\
\hspace{1em}Bienenelfe-1.1     & 0.87 & 0.56 & 0.65 & 0.56 \\
\hspace{1em}Qwen3.5-27b        & 0.83 & 0.52 & 0.62 & 0.62 \\
\hspace{1em}Gigachat4-37b-a4b  & 0.89 & 0.48 & 0.60 & 0.60 \\
\hspace{1em}Spark-x2.6-4b      & 0.88 & 0.47 & 0.58 & 0.61 \\
\hline
\multicolumn{5}{@{}l}{\emph{OAEI 2026 participants}} \\
\hspace{1em}LogMap KG          & 0.68 & 0.65 & 0.61 & -- \\
\hspace{1em}Matcha             & 0.56 & 0.72 & 0.59 & -- \\
\hspace{1em}MOSAIC$^\dagger$   & 0.60 & 0.49 & 0.52 & -- \\
\hspace{1em}Agent-OM$^\dagger$~\cite{qiang_agent-om_2024} & 0.70 & 0.28 & 0.39 & -- \\
\hspace{1em}TIM                & 0.37 & 0.40 & 0.34 & -- \\
\hspace{1em}SECEA              & 0.18 & 0.52 & 0.23 & -- \\
\hline
\end{tabular}

\smallskip
\begin{minipage}{\linewidth}\scriptsize
$^\ast$~Inkling model was reminded to finish the task after 60 and 100 model replies (steps); otherwise run as the other models (see text).
$^\dagger$~Results provided by the system's authors.
\end{minipage}
\end{table}

% Optional: for the supplemental material if space is short. Without second
% opinions; the values with them are in cases.tsv of the benchmark.
\begin{table}[t]
\caption{F1 on each test case of the DH track: Semantic-Agent without second
opinions (mean over three runs) and the OAEI 2026 participants as
published. The best value of
each test case is in bold. Test cases: arch1 DEFC--PACTOLS, arch2 iDAI--PACTOLS,
arch3 IronAgeDanube--PACTOLS, arch4 PACTOLS--PARTHENOS, cult1 iDAI--PARTHENOS,
cult2 OeAI--PARTHENOS, dhcs1 DHA--UNESCO, dhcs2 TaDiRAH--UNESCO. --:~not
provided or not successful, counted as zero.}
\label{tab:dh-cases}
\centering
\scriptsize
\setlength{\tabcolsep}{3pt}
\begin{tabular}{@{}lccccccccc@{}}
\hline
System & arch1 & arch2 & arch3 & arch4 & cult1 & cult2 & dhcs1 & dhcs2 & Mean \\
\hline
\multicolumn{10}{@{}l}{\emph{Semantic-Agent}} \\
\hspace{1em}Claude Fable 5.2   & 0.84 & 0.65 & 0.94 & \textbf{0.91} & 0.75 & 0.85 & 0.83 & 0.67 & \textbf{0.81} \\
\hspace{1em}Claude Opus 5.5    & 0.85 & \textbf{0.67} & 0.88 & 0.84 & \textbf{0.77} & 0.86 & 0.84 & \textbf{0.72} & 0.80 \\
\hspace{1em}Claude Haiku 5.5   & 0.71 & 0.49 & 0.86 & 0.80 & 0.72 & \textbf{0.87} & 0.76 & 0.65 & 0.73 \\
\hspace{1em}GPT-6 Luna         & 0.63 & 0.36 & 0.77 & 0.73 & 0.58 & 0.80 & 0.57 & 0.26 & 0.59 \\
\hspace{1em}Inkling-2-mini$^\ast$ & 0.87 & 0.59 & \textbf{1.00} & 0.84 & 0.64 & 0.86 & \textbf{0.92} & 0.64 & 0.79 \\
\hspace{1em}Qwen4-35b-a3b      & 0.69 & 0.54 & 0.82 & 0.83 & 0.67 & 0.81 & 0.79 & 0.43 & 0.70 \\
\hspace{1em}Bienenelfe-1.1     & 0.77 & 0.40 & 0.85 & 0.84 & 0.42 & 0.55 & 0.81 & 0.56 & 0.65 \\
\hspace{1em}Qwen3.5-27b        & 0.82 & 0.28 & 0.75 & 0.78 & 0.41 & 0.69 & 0.69 & 0.52 & 0.62 \\
\hspace{1em}Gigachat4-37b-a4b  & 0.82 & 0.36 & 0.75 & 0.81 & 0.32 & 0.66 & 0.51 & 0.56 & 0.60 \\
\hspace{1em}Spark-x2.6-4b      & 0.75 & 0.38 & 0.80 & 0.73 & 0.25 & 0.65 & 0.60 & 0.47 & 0.58 \\
\hline
\multicolumn{10}{@{}l}{\emph{OAEI 2026 participants}} \\
\hspace{1em}LogMap KG          & 0.90 & 0.50 & 0.53 & 0.77 & 0.30 & 0.81 & 0.44 & 0.59 & 0.61 \\
\hspace{1em}Matcha             & \textbf{0.95} & 0.30 & 0.73 & 0.83 & 0.39 & 0.81 & 0.14 & 0.57 & 0.59 \\
\hspace{1em}MOSAIC$^\dagger$   & 0.74 & 0.27 & 0.73 & 0.74 & --   & 0.66 & 0.38 & 0.64 & 0.52 \\
\hspace{1em}Agent-OM$^\dagger$ & 0.46 & 0.10 & --   & 0.50 & 0.41 & 0.55 & 0.63 & 0.50 & 0.39 \\
\hspace{1em}TIM                & 0.62 & 0.19 & 0.36 & 0.58 & 0.22 & 0.61 & 0.15 & --   & 0.34 \\
\hspace{1em}SECEA              & 0.22 & 0.10 & 0.18 & 0.38 & 0.13 & 0.59 & 0.08 & 0.14 & 0.23 \\
\hline
\end{tabular}

\smallskip
\begin{minipage}{\linewidth}\scriptsize
$^\ast$, $^\dagger$:~as in Table~\ref{tab:dh}.
\end{minipage}
\end{table}

Semantic-Agent outperformed every participant of OAEI~2026 with each Claude model (Table~\ref{tab:dh}). With Claude Fable~5.2, the \code{matcher} reached a mean F1 of 0.81, 0.20 above the best participant (LogMap KG, 0.61), followed by Claude Opus~5.5 (0.80) and, among the open-weight models, by Inkling-2-mini
(0.79, and 0.80 with second opinions on). 13 of the 20 configurations exceeded 0.61. 4 of the 6 open-weight models exceeded this score in at least one configuration. Precision lay between 0.81 and 0.90 in each configuration, above that
of every participant (at most 0.70), and the highest recall (0.81) exceeded that of the best participant (0.72). Per test case (Table~\ref{tab:dh-cases}), the
best configuration exceeded the best participant on seven of the eight test cases.
The best-performing open-weight model configuration outperformed the best participating system on six of the eight test cases. 

The second-opinion tool had no consistent effect when using the same model. It changed the mean F1 by at
most 0.01 for six of the ten models, raised it for one ($+0.03$) and lowered it for three ($-0.03$ to $-0.09$). The models also used the tool unevenly: Claude
Fable~5.2 requested a second opinion in one of its 24 runs with the tool and
Claude Opus~5.5 in four, whereas Claude Haiku~5.5 did so in 22. A run took on
average 5 to 11 steps and 57 to 106 seconds with an off-the-shelf model, and 12 to
62 steps with an open-weight model.

\begin{table}[t]
\caption{Error analysis of the DH runs with the off-the-shelf models (48 runs per
model, both settings). Reference mappings over all runs, in percent: found, or
missed in one of three ways: not retrieved, never a candidate; not kept, retrieved as a candidate but rejected;
not examined, at least one of the entities never examined. 1:n: share of the missed
mappings for which the agent kept another reference mapping instead (also counted in the three columns of missed mappings).
F1: mean over both settings, against the reference as published and with the gap
mappings added (see text).}
\label{tab:dh-errors}
\centering
\scriptsize
\setlength{\tabcolsep}{4pt}
\begin{tabular}{@{}lccccccc@{}}
\hline
 & \multicolumn{4}{c}{Reference mappings (\%)} & & \multicolumn{2}{c}{F1} \\
\cline{2-5}\cline{7-8}
Model & found & not kept & not retrieved & not examined & 1:n (\%) & published & with gaps \\
\hline
Claude Fable 5.2 & 80.7 & 9.1  & 10.1 & 0.1 & 34 & 0.80 & 0.83 \\
Claude Opus 5.5  & 75.8 & 11.7 & 10.8 & 1.7 & 34 & 0.80 & 0.83 \\
Claude Haiku 5.5 & 65.3 & 15.0 & 15.7 & 4.1 & 16 & 0.71 & 0.74 \\
GPT-6 Luna       & 52.0 & 22.6 & 23.4 & 2.0 &  9 & 0.59 & 0.60 \\
\hline
\end{tabular}
\end{table}

\begin{table}[!htbp]
\caption{Results comparing against the OAEI 2026 Anatomy track: size, precision (P), recall
(R), F1 and recall+ (R+) of each alignment. Semantic-Agent: the
\texttt{large-matcher}, one run per model. OAEI 2026 participants and the
baseline StringEquiv as published~\cite{ontology_alignment_evaluation_initiative_oaei_2026}, ordered by F1. The
best value of each column, baseline aside, is in bold. Time: as published for
the systems run by the organisers, none for alignments submitted by their
authors (--); ours include the latency of the model APIs.}
\label{tab:anatomy}
\centering
\scriptsize
\setlength{\tabcolsep}{5pt}
\begin{tabular}{@{}lrccccr@{}}
\hline
System & Size & P & R & F1 & R+ & Time \\
\hline
\multicolumn{7}{@{}l}{\emph{Semantic-Agent}} \\
\hspace{1em}Claude Opus 5.5    & 1,495 & 0.962 & 0.949 & \textbf{0.955} & 0.874 & 0:35:40 \\
\hspace{1em}GPT-5.5            & 1,464 & 0.971 & 0.937 & 0.954 & 0.848 & 1:49:33 \\
\hspace{1em}Claude Haiku 5.5   & 1,467 & 0.957 & 0.926 & 0.941 & 0.818 & 0:37:04 \\
\hline
\multicolumn{7}{@{}l}{\emph{OAEI 2026 participants}} \\
\hspace{1em}DRAMA~\cite{oefler_drama_2026} & 1,536 & 0.945 & \textbf{0.957} & 0.951 & \textbf{0.902} & -- \\
\hspace{1em}Matcha             & 1,485 & 0.951 & 0.931 & 0.941 & 0.820 & 0:00:38 \\
\hspace{1em}LogMapBioLLM\cite{lushnei_large_2026}       & 1,505 & 0.936 & 0.929 & 0.932 & 0.813 & -- \\
\hspace{1em}ALIN               & 1,408 & 0.967 & 0.898 & 0.931 & 0.733 & 0:38:36 \\
\hspace{1em}Agent-OM~\cite{qiang_agent-om_2024} & 1,356 & \textbf{0.979} & 0.875 & 0.924 & 0.674 & 27:23:53 \\
\hspace{1em}CHARM              & 1,520 & 0.914 & 0.916 & 0.915 & 0.780 & -- \\
\hspace{1em}LogMapBio          & 1,567 & 0.885 & 0.915 & 0.900 & 0.777 & 2:06:43 \\
\hspace{1em}LogMapLLM~ & 1,322 & 0.965 & 0.842 & 0.899 & 0.588 & -- \\
\hspace{1em}LogMapKG           & 1,402 & 0.917 & 0.848 & 0.881 & 0.602 & 0:00:07 \\
\hspace{1em}LogMap~\cite{aroyo_logmap_2011} & 1,402 & 0.917 & 0.848 & 0.881 & 0.602 & 0:00:09 \\
\hspace{1em}Mosaic             & 1,416 & 0.858 & 0.801 & 0.829 & 0.482 & -- \\
\hspace{1em}LogMapLite         & 1,147 & 0.962 & 0.728 & 0.828 & 0.288 & 0:00:02 \\
\hspace{1em}LSMatch            & 1,009 & 0.952 & 0.634 & 0.761 & 0.037 & 0:00:12 \\
\hspace{1em}SECEA              & 1,816 & 0.126 & 0.151 & 0.137 & 0.035 & 0:00:13 \\
\hline
\multicolumn{7}{@{}l}{\emph{Baseline}} \\
\hspace{1em}StringEquiv        & 946   & 0.997 & 0.622 & 0.766 & 0.000 & -- \\
\hline
\end{tabular}
\end{table}

\paragraph{Error analysis.} Three sources account for the missed mappings
(Table~\ref{tab:dh-errors}). The first is candidate retrieval (\emph{not retrieved}): 10.1\% to 23.4\% of
the reference mappings were missed and never retrieved as candidates, although the agent had been shown the entities concerned. 75\% to 93\% of these fell on the two \textit{cultural heritage} test cases. Corresponding period terms often have no shared word. In \emph{cult1}, 38 of the 52 reference
mappings involve a concept labelled in German only, and 33 share no word; in
\emph{cult2}, most of these misses share only a general word, as in \code{Middle
Chalcolithic}~= \code{Middle Eneolithic}. The second is judgment (\emph{not kept}): 9.1\% to 22.6\% of the reference mappings were
retrieved as candidates but rejected. The 
third, 0.1\% to 4.1\%, were \emph{not examined}. An entity is considered examined if its name was shown to the agent. 

Across these three kinds, the reference alignment itself is worth discussing. Its 15 groups of
mappings that share a concept limit the recall of a one-to-one alignment to 82\% to 90\% on
four test cases, and account for 34\% of the misses of Claude Fable~5.2 and
Claude Opus~5.5 (\emph{1:n} in
Table~\ref{tab:dh-errors}).  The reference also lacks 15 mappings that each of the three
strongest models (Claude Fable~5.2, Claude Opus~5.5 and Inkling-2-mini) kept in
most of its runs, such as \code{Menhire}~= \code{menhir} and
\code{Mittelbronzezeit}~= \code{Middle Bronze age}; for 11 of them, the reference
of another test case maps the same concept to one with an equivalent label.
Adding these mappings would raise the mean F1 of each model, by 0.006 to 0.031
(for each of the three strongest models, we added only the mappings that the other
two agreed on). Conversely, we found no sign of influence due to leakage
of the reference: each model proposed the
missing mappings at a rate comparable to its recall of the reference mappings
(ratio 0.82 to 1.41). The three strongest models kept all mappings of
a one-to-many group in only 5\% to 24\% of the cases in which they kept any of them,
against 63\% to 76\% expected from their recall of the other reference mappings. None kept the reference's most doubtful mapping, such as \code{Grabstatuen} (grave statues)~= \code{statue menhir}. The weakness of most open-weight models on \emph{cult1} is largely cross-lingual:
on its concepts labelled in German only, the Claude models recalled 73\% to 86\% of
the reference mappings, and Gigachat4-37b-a4b and Spark-x2.6-4b 8\% and 4\%, against
52\% and 44\% on the concepts that also have an English label.

% The task description is part of the method. In a preliminary round with the same
% six open-weight models, the task named only the two vocabularies: of the 3,718
% mappings kept, 598 were not equivalences and 280 were oriented from target to
% source, both of which the OAEI rules count as false positives. The task reported
% here therefore states the relation and the direction. Since the step and time
% limits were raised at the same time, we do not compare the two rounds further.

\paragraph{Anatomy track.} The track aligns the Adult Mouse Anatomy (2,744
classes) with the anatomy part of the NCI Thesaurus (3,304 classes), against a
reference of 1,516 equivalences. Recall+ is the
recall on the 573 reference mappings that a match of identical normalised labels
does not find. We ran the \code{large-matcher} of \code{Semantic-Agent~0.1.0b1} once
with each of Claude Opus~5.5, GPT-5.5\footnote{OpenAI, \texttt{gpt-5.5}, through
the OpenAI API.} and Claude Haiku~5.5, at medium reasoning effort, with the task
to match the two ontologies with equivalences only, and limits of 300 steps and
21,600 seconds.

With Claude Opus~5.5 and GPT-5.5, the \code{large-matcher} reached F1 scores
of 0.955 and 0.954, the two highest F1 scores in Table~\ref{tab:anatomy}, slightly above DRAMA (0.951), which uses GPT-5.5 as well, the best
participant of OAEI~2026 (Table~\ref{tab:anatomy}). With Claude Haiku~5.5 it reached 0.941, equal to Matcha, the second participant. All three runs combined
a precision of at least 0.957 with a recall of at least 0.926; DRAMA retains the
highest recall (0.957) and recall+ (0.902), followed by the run with Claude
Opus~5.5 (0.949 and 0.874). 
% For the text, if wanted: Claude Opus 5.5 took 18 steps and 299 judgment
% requests, with 584,200 input tokens for the agent and 1,636,242 for the
% judgments; GPT-5.5 40 steps, 304 requests, 916,410 and 1,018,391; Claude
% Haiku 5.5 14 steps, 351 requests, 510,971 and 2,008,489.

\section{Conclusion and Future Work}
Semantic-Agent provides language-model agents with a shared, persistent
workspace for ontology engineering, in which each change can be reviewed: the evidence on which it is based, whether this evidence is still current, and who decided. Its agents and pipelines support question answering, editing, matching and concept placement with off-the-shelf or self-hosted models, interactively or within automated workflows. A functional evaluation on 28 tasks shows that its capabilities work end to end, and its matching agents score above the best participants of two OAEI 2026 tracks. 

Moreover, some open-weight models, including Inkling-2-mini and models from the Qwen family, achieved performance comparable to that of off-the-shelf models such as Claude Haiku. On the OAEI Humanities track, the small reasoning model, Inkling-2-mini, performed nearly as well as the large general model, Claude Fable~5.2, suggesting a potential performance ceiling on this track. Further error analysis revealed that most models consistently identified several correspondences absent from the reference alignments, suggesting potential gaps in the reference dataset. Future work will focus on more extensive evaluation and benchmarking to assess the breadth and limits of the system's capabilities. 

Semantic-Agent has several known limitations. The current \code{large-matcher} supports only one-to-one correspondences, and context window management is not yet optimised for smaller, locally deployed models. Models with context windows of fewer than 256K tokens may fail to complete longer tasks, as the system does not currently support automatic context compaction. Given its broader role as knowledge infrastructure supporting multiple ontology engineering tasks, versioned evidence, and human governance, our future work will focus on further engineering and optimisation to make the system more suitable for production use.

\paragraph*{\textbf{Supplemental Material Statement:}}
\mbox{}\par\noindent

\begin{itemize}
    \item \noindent The source code of Semantic-Agent is available at: \url{https://github.com/Semantic-Agent/Semantic-Agent}
    \item \noindent The evaluation datasets are available at: \url{https://github.com/Semantic-Agent/semantic-agent-eval}
    \item \noindent The supplementary figures are available at: \url{https://semantic-agent.github.io}
    \item \noindent The raw evaluation results are available at: \url{https://github.com/Semantic-Agent/semantic-agent-benchmark-result}
\end{itemize}

\begin{credits}
% \subsubsection{\ackname} 
% The authors are grateful to Professor Donna Kurtz for her invaluable support, constructive feedback, and inspiring vision for this work.
\subsubsection{\discintname}
N/A
\section*{Use of Generative AI}

During the preparation of this work, the author(s) used Claude (Code) and ChatGPT Research Workspace in order to: literature search, grammar and spelling check, content enhancement, improve writing style, and paraphrase and reword, as well as LaTeX formatting and coding. After using these tools/services, the authors reviewed and edited the content as needed and take full responsibility for the publication’s content.

\end{credits}

\bibliographystyle{splncs04}
\bibliography{references}
%
%\appendix

%\input{09_Appendix}
\end{document}